\documentclass{article}

\usepackage[preprint]{neurips_2025}

\usepackage{amsmath,amssymb}
\usepackage{graphicx}
\usepackage{booktabs}
\usepackage{xcolor}
\usepackage{hyperref}
\usepackage{url}
\usepackage{microtype}
\usepackage{caption}
\usepackage{enumitem}

\hypersetup{colorlinks=true, linkcolor=blue, citecolor=blue, urlcolor=blue,
  pdftitle={Rootstock-1B: Training a 1B Language Model from Scratch on One Consumer GPU},
  pdfauthor={Chad A. Capps}}

\title{Rootstock-1B: Training a 1B Language Model\\from Scratch on One Consumer GPU}

\author{%
  Chad A. Capps\\
  Independent Researcher\\
  \texttt{Chad.Capps@me.com}
}

\begin{document}
\maketitle

\begin{abstract}
We report the complete training of Rootstock-1B, a 1.084B-parameter English and Python language model, on a single RTX~3090 over about six months. A 681M-parameter model was pretrained on 39.8B tokens, grown in depth to 1.084B parameters and trained on 6.8B more, then given supervised fine-tuning and reinforcement learning with verifiable rewards. The whole project, including evaluations, discarded runs and data generation, used 2{,}689 GPU-hours and about 1{,}548\,kWh. At every stage we tried to select high-quality data sources, and we document what was chosen, what was checked and what was rejected; we ran no data ablations, so we do not claim these choices caused the results. At about 46.6B training tokens the base model scores above Pythia-1B and OLMo-1B checkpoints with the same token count on eight of ten tasks, and a control taken before learning-rate decay shows that part of this lead does not depend on the final decay. The chat model is competitive with 1.5--1.7B open models on function calling and passage-grounded question answering but well behind them on math, code and unseen instruction constraints. We report the failed runs alongside the successful ones, including a reinforcement-learning run that collapsed and another that drifted past our quality gates.
\end{abstract}

\section{Introduction}
\label{sec:intro}

Small open language models are usually trained on trillions of tokens with clusters of accelerators \citep{allal2025smollm2,qwen2024qwen25,olmo2024olmo2}. This paper asks a narrower question: how capable a model can one person train from scratch on one consumer GPU, in about six months, if each stage uses carefully chosen data?

Our answer is Rootstock-1B. It was pretrained at 681M parameters, grown to 1.084B by inserting layers, fine-tuned for chat, tool calling and Python file work, and trained with reinforcement learning (RL) on tasks whose answers can be checked by a program. Every run, including the failed ones, used the same RTX~3090 (24\,GB). The contributions are:
\begin{itemize}[leftmargin=*,itemsep=2pt]
  \item A full account of the process with every GPU-hour counted, including evaluations, teacher-model data generation, runs that were discarded, and an accidental restart (Section~\ref{sec:compute}).
  \item A record of data selection at each stage: sources chosen for quality, samples read before bulk runs, sets rejected after inspection, and decontamination (Section~\ref{sec:data}).
  \item Measurements from inside the run: generative scores rose only during learning-rate decay (Section~\ref{sec:anneal}); the model grown in depth from the annealed 681M checkpoint ended above it on SQuAD and on most commonsense tasks but below it on code and math (Section~\ref{sec:growth}); and two RL runs failed in different ways (Section~\ref{sec:rl}).
  \item A comparison against intermediate checkpoints of Pythia-1B and OLMo-1B at matched training tokens, with a control taken before learning-rate decay (Section~\ref{sec:peers}).
\end{itemize}
We release the base and chat models, with their tokenizer, under the Apache-2.0 license at \url{https://huggingface.co/ccapps42/Rootstock-1B} and \url{https://huggingface.co/ccapps42/Rootstock-1B-chat}. Rootstock-1B-chat is the base model after supervised fine-tuning (Section~\ref{sec:sft}) and 50 steps of reinforcement learning (Section~\ref{sec:rl}); unless labelled otherwise, chat results in this paper are for this model.

The model was built to be a base that others can extend, and its name reflects that. A rootstock is the root system onto which other plants are grafted. Rootstock-1B is meant to serve the same role: a fixed base model to which add-on modules, such as adapters for new skills, can be attached and trained against its released weights and tokenizer. For that reason we grew the base to 1.084B parameters, on the view that modules extend the range of domains a model covers but not its reasoning ability, which only a larger base improves. The special tokens were reserved before pretraining and seven of them are unused, so new formats can be added without changing the vocabulary or the embedding shape that any module depends on.

\section{Setup}
\label{sec:setup}

\paragraph{Hardware.} One RTX~3090 (24\,GB) in a desktop running Windows~11. Triton is not available on this platform, so \texttt{torch.compile} was not used. All training used bf16 autocast over fp32 master weights, chunked cross-entropy, and activation checkpointing where memory required it. The whole machine drew 575.8\,W on average under training load, measured at the wall over 24 hours.

\paragraph{Architecture.} A pre-norm decoder-only transformer \citep{vaswani2017attention,xiong2020prenorm} of width 1{,}536 with RMSNorm \citep{zhang2019rmsnorm}, SwiGLU feed-forward blocks of hidden size 4{,}096 \citep{shazeer2020glu}, grouped-query attention with 12 query and 4 key/value heads of dimension 128 \citep{ainslie2023gqa}, RMSNorm on queries and keys before rotary embeddings \citep{henry2020qknorm,dehghani2023vit22b,su2021rope}, no biases, and tied input and output embeddings. The 681M model has 24 layers and the grown model 40.

\paragraph{Tokenizer.} We trained a byte-level BPE tokenizer with 50{,}304 entries on a 6~GB sample drawn at the flat-phase mix proportions, about 30\% of it Python. Text is pre-split with the GPT-4 (cl100k) pattern, which keeps runs of spaces together, so the indentation of a Python line is a single token at common depths and the newline before it is a separate token. Digits are split one per token, and the byte-level fallback leaves no input unknown. On a sample of the training mix the tokenizer averages 3.88 characters per token, 10.7\% more tokens than cl100k with half its vocabulary. Sixteen entries were reserved before training: a document separator, a padding token, two turn delimiters, system, user and assistant role tokens, tool-call and tool-result markers, and seven spares that were never used.

\paragraph{Optimization.} Muon \citep{jordan2024muon} updates the two-dimensional weight matrices and 8-bit AdamW \citep{loshchilov2017adamw,dettmers2021adam8bit} the embeddings and norms. Pretraining used 524{,}288 tokens per optimizer step, peak learning rates of 0.02 (Muon) and $3\times10^{-4}$ (AdamW) for the 681M model and half that for the grown model, and an exponential moving average (EMA) of the weights with decay 0.999. The released base model uses the EMA weights (Section~\ref{sec:growth}).

\paragraph{Evaluation.} Base models were scored with the LM Evaluation Harness \citep{evalharness} (version 0.4.11) zero-shot on HellaSwag \citep{zellers2019hellaswag}, ARC \citep{clark2018arc}, PIQA \citep{bisk2020piqa}, WinoGrande \citep{sakaguchi2019winogrande} and LAMBADA \citep{paperno2016lambada}, and with our own harness on HumanEval \citep{chen2021humaneval}, MBPP \citep{austin2021mbpp}, GSM8K \citep{cobbe2021gsm8k} and SQuAD~v2 \citep{rajpurkar2018squad2}. Our harness reproduces Pythia-1B's published zero-shot scores \citep{biderman2023pythia} to within 0.5 points on all five tasks reported there. Chat models were scored with greedy decoding on BFCL \citep{patil2025bfcl}, IFEval \citep{zhou2023ifeval}, IFBench \citep{pyatkin2025ifbench}, the code and math tasks above, and a 316-episode test of Python file work using tools (the agent test, Section~\ref{sec:sft}). Paired comparisons on the same items use the exact McNemar test; $p$-values are not corrected for the number of tests unless stated.

\section{Data selection}
\label{sec:data}

At each stage we tried to select high-quality data sources. This section records what that meant in practice. We did not compare data mixes in controlled runs, so the results in later sections should not be read as evidence that these choices were responsible for them.

\paragraph{Pretraining.} The flat phase used 38.1B tokens: Nemotron-CC web text and synthetic question--answer pairs from its high-quality tier \citep{su2024nemotroncc} (12.8B), SwallowCode-v2 Python, which an LLM rewrote for style and correctness \citep{fujii2025swallow} (10.7B), SwallowMath-v2 and FineMath-4+ \citep{fujii2025swallow,allal2025smollm2} (5.9B), PG-19 books \citep{rae2019pg19} (2.9B), Reddit comments and SODA dialogues \citep{kim2022soda} (2.2B), Wikipedia (2.0B) and FineWeb-Edu \citep{penedo2024fineweb} (1.2B). The mix is deliberately weighted toward Python (28\%) and math (16\%).

\paragraph{Anneal and growth.} The 5.8B-token anneal mix added OpenMathInstruct-2 problems and solutions \citep{toshniwal2024omi2} to the same sources. Every anneal and growth document was checked against all earlier training data by a hash of its first 32 tokens, and documents already seen were dropped; for example, 457{,}651 Nemotron-CC question--answer documents were removed from the anneal for this reason. The exceptions were PG-19 and SODA, which were repeated, and 2.6B tokens of Python in growth phase~2, repeated from the flat phase after unseen SwallowCode ran out.

\paragraph{Supervised fine-tuning.} Public sets were chosen per skill: xLAM \citep{liu2024apigen}, ToolACE \citep{liu2024toolace}, Glaive and Hermes function-calling data for tool calls; smol-constraints \citep{allal2025smollm2} for instruction constraints; self-oss-instruct for code; MetaMathQA \citep{yu2023metamath} for math; and SmolTalk2 system-prompt chats. For skills without a suitable public set we generated data locally with Qwen3-8B \citep{yang2025qwen3} as the teacher (tone rewriting, Python file-tool episodes, and 26{,}222 instruction-constraint answers), read a sample before each bulk run, and kept a constraint answer only if a program confirmed that every constraint was met. Two sets were rejected after inspection: the augmented-math split of OpenMathInstruct-2, after about half of 12 sampled solutions had wrong reasoning, and MetaMathQA's GSM\_SV questions, for defective wording. All added SFT data was filtered against IFEval, IFBench, HumanEval, MBPP and the GSM8K test set by word 10-gram overlap, which removed 96 code examples and 26 constraint examples.

\paragraph{Reinforcement learning.} Constraint prompts whose source was a jailbreak collection were removed, because their rewards checked only the response format. Math problems with single-digit answers were removed. Tool-calling tasks were screened so that training used tasks the model sometimes solved and sometimes failed. Rewarded samples were read for reward hacking throughout.

\paragraph{Compromises.} Selection relied on published quality labels, automatic filters and reading samples; nobody read every document. Some data was repeated, as noted above. An audit of rewarded RL math samples found that 11\% reached the right answer through wrong reasoning (Section~\ref{sec:rl}).

\section{Pretraining}
\label{sec:pretrain}

\subsection{Flat phase and anneal}
\label{sec:anneal}

The 681M model trained for 65{,}000 steps (34.1B tokens) at a constant learning rate with 2{,}048-token sequences, then annealed for 11{,}000 steps (5.8B tokens) with a cosine decay to zero, a new data mix (Section~\ref{sec:data}), and context lengths of 4{,}096 and then 8{,}192 tokens (RoPE base raised from $10^4$ to $5\times10^5$). The first 2{,}000 steps were a linear warmup. In all, the 681M model saw 39.85B tokens and the grown model 46.61B. Two discarded runs, an aborted first start (355 steps) and an accidental restart from scratch (525 steps), used another 0.46B tokens; they are included in the compute totals of Section~\ref{sec:compute} but not in either model's token count.

\begin{figure}[htbp]
  \centering
  \includegraphics[width=\linewidth]{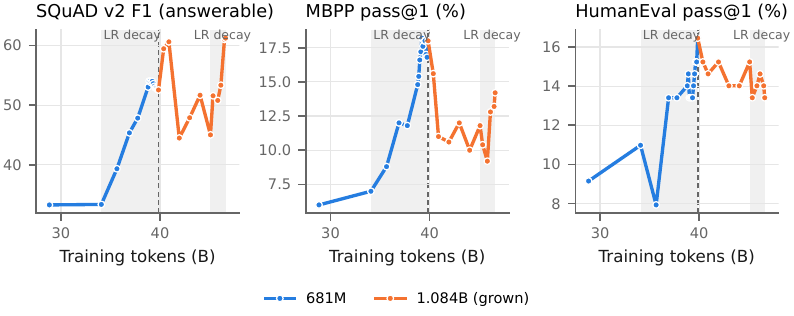}
  \caption{Generative evaluations through pretraining, by training tokens. Shaded spans mark learning-rate decay. The dashed line marks the step at which the 681M model was grown to 1.084B; the grown model's points are its EMA weights. HumanEval has 164 problems, so single-checkpoint changes of a few points are within noise.}
  \label{fig:ladder}
\end{figure}

Figure~\ref{fig:ladder} shows that the generative tasks did not improve during the last 10{,}000 constant-rate steps: answerable SQuAD~v2 F1 was 33.29 at step 55{,}000 and 33.37 at 65{,}000. The first 9{,}000 decay steps, which used fewer tokens, raised it to 53.04 and MBPP from 7.0\% to 14.8\% (53 problems gained, 14 lost; $p<10^{-4}$). This agrees with work showing that much of the measured gain arrives during the cooldown \citep{hagele2024scaling,hu2024minicpm,bergsma2025straight}. The decay and the change of data mix happened together, so this experiment cannot separate them.

GSM8K shows how specific some of the gain was. It rose from 0.9\% to 26.7\% during the anneal, whose mix contained OpenMathInstruct-2 problems in the same word-problem format, and fell back to 1.5\% after growth, when that data was no longer in the mix. LAMBADA fell during the anneal (54.2 to 45.5) and recovered after growth.

\subsection{Depth growth}
\label{sec:growth}

Training a 1.084B model from scratch would have taken several more months on this GPU, so we grew the annealed 681M model instead. One new layer was inserted after each of layers 4 to 19, taking the depth from 24 to 40. Each new layer is a copy of the layer before it with its attention and feed-forward output projections set to zero, the initialization used by LLaMA~Pro \citep{wu2024llamapro}; the model therefore computes exactly the same function at the start of growth. Unlike LLaMA~Pro we trained all layers.

We chose this operator after a four-arm probe of 200 steps each. The four operators (this one, SOLAR-style stacking \citep{kim2023solar}, and two variants that interleave copied layers) were within 0.5\% of each other in held-out perplexity, so the choice was made on other grounds: this operator preserves the function exactly, and its new layers do not start as duplicates of existing ones. \citet{bu2025depth} report that zero-initialized expansion can hinder feature learning; in our run the new layers did take part (removing them at step 2{,}000 raised perplexity by 6.7\%), but we did not test the alternatives beyond 200 steps, and we did not compare growth with training the larger model from scratch.

Growth used 12{,}900 steps (6.8B tokens) in three phases: a short recovery phase on the old mix, a phase on new data at constant learning rate, and a final 2{,}900-step linear decay to zero. Generative scores fell during the constant-rate phase and recovered during the decay (Figure~\ref{fig:ladder}). For the frozen base we chose the EMA weights over the raw weights, because the raw weights scored 5.4 points lower on LAMBADA.

\section{Post-training}
\label{sec:post}

\subsection{Supervised fine-tuning}
\label{sec:sft}

We fine-tuned with the pretraining code, keeping Muon at one tenth of the pretraining learning rates, with 4{,}096-token sequences, 131{,}072 tokens per step, and loss on assistant turns only. Chat turns and tool calls are marked with reserved tokens; tools are shown to the model as Python function signatures and calls are written as JSON.

The final SFT model (SFT2b) trained for one epoch on 324{,}591 examples (149.3M tokens, 57.9M of them supervised): tool calling 103{,}338, instruction constraints 58{,}227, grammar correction 50{,}000, passage-grounded question answering 25{,}000, tone rewriting 18{,}700, code in chat 18{,}266, general chat 17{,}054, Python file-tool episodes 14{,}741, math 14{,}441, and Wikipedia summaries 8{,}721.

It took three rounds to reach this mix, and the proportions traded off against each other. The first full model (SFT~801) had no instruction-constraint data and put all code inside tool calls; it scored 16.1 on IFEval and 0.0 on HumanEval in plain chat. Adding constraint, code and chat data (SFT2) raised IFEval to 54.0 and HumanEval to 17.7 but lowered the BFCL live-category score from 55.4 to 49.6. Doubling the tool-calling data (SFT2b) brought BFCL back to 70.5 overall. The IFEval gain is within the training distribution, because the constraint data uses the same constraint types as IFEval; IFBench, whose constraints are new, did not improve (Table~\ref{tab:chat}).

The agent test gives the model a Python file-tool environment and a task: run a script, fix a failing one, write a file, or create a script from a description. An episode succeeds if the task's check passes. For ``create'' tasks the check is only that the script runs and the answer quotes its output; on an earlier model, 6 of 44 scripts that passed this check were also correct.

\subsection{Reinforcement learning}
\label{sec:rl}

We used GRPO \citep{shao2024deepseekmath} without per-group standard-deviation scaling and with a constant length normalizer \citep{liu2025drgrpo}, eight samples per task, a KL penalty of 0.02 to the SFT model, and learning rates one tenth of SFT. Samples that hit the token limit were left out of the loss \citep{yu2025dapo}.

\paragraph{A collapsed run.} A first RL stage, trained only on Python tool tasks from SFT~801, raised agent-test success from 0.816 to 0.918 by step 100, then degraded from about step 180 into incoherent text and was stopped at step 247. We did not determine the cause.

\paragraph{The final model.} RL from SFT2b mixed six task types per step (create, fix and write episodes, tool calls, math, instruction constraints; 20 tasks of 8 samples). Before starting we fixed gates against SFT2b: BFCL, the tool-call test and the held-out SFT losses within 2\% relative, SQuAD within 2 points, and no significant paired loss on HumanEval, MBPP or the agent test. The second 50-step pilot passed every gate and raised agent success from 0.810 to 0.889 (34 episodes gained, 9 lost; $p=0.0002$). GSM8K (17.4 to 19.1, $p=0.083$), IFEval (51.9 to 54.3, $p=0.10$) and the other tasks showed no detectable change. This checkpoint is the final chat model, released as Rootstock-1B-chat.

\begin{figure}[htbp]
  \centering
  \includegraphics[width=\linewidth]{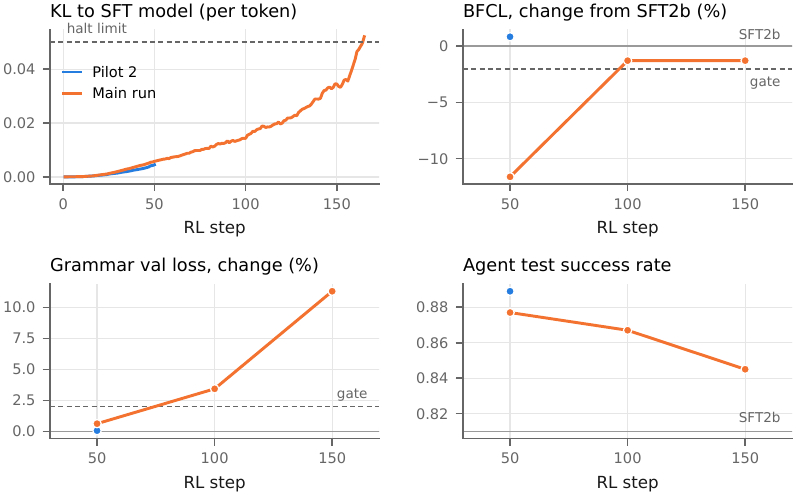}
  \caption{RL runs from SFT2b. Top left: KL divergence to the SFT model per token, averaged over 10 steps; the main run stopped at the halt limit. Other panels: three of the pre-set gates at the evaluated checkpoints, with SFT2b as the reference. Pilot~2 at step 50 (blue) is the final model.}
  \label{fig:rlvr}
\end{figure}

\paragraph{A run that drifted.} A longer run with a larger tool-task pool stopped itself at step 165, when the KL divergence to the SFT model passed a preset limit of 0.05 per token (Figure~\ref{fig:rlvr}). None of its evaluated checkpoints passed every gate. At step 50, BFCL fell 11.6\% because the model often declined to call a tool, claiming a required argument was missing when the prompt supplied it. At step 100 the held-out grammar loss was 3.4\% above SFT2b, and at step 150 it was 11.5\% above, with SQuAD F1 2.4 points lower. The KL limit was therefore too loose to protect held-out quality.

\paragraph{Reward audit.} The math reward checks only the final number. Qwen3-8B judged a random 100 of pilot~2's 271 rewarded math samples, and we then read all 100. Eleven reached the correct answer through wrong reasoning, such as errors that cancel or an invented step (95\% Wilson interval 6--19\%); the judge alone flagged 16. All eleven had positive advantage, so training reinforced them. We did not measure the rate for SFT2b, so we cannot say whether RL increased it.

\paragraph{Selection.} The final model was chosen from seven evaluated RL checkpoints using the test sets reported here, with one seed per run, so its scores are probably slightly optimistic.

\section{Results}
\label{sec:results}

\subsection{Base model against open models at matched tokens}
\label{sec:peers}

\begin{figure}[htbp]
  \centering
  \includegraphics[width=\linewidth]{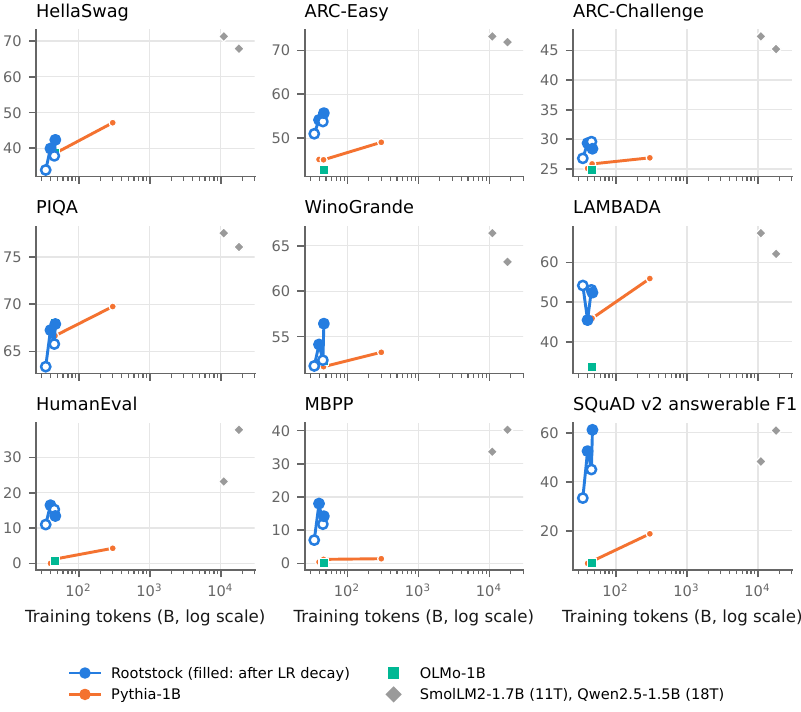}
  \caption{Base-model scores by training tokens. Hollow markers are our checkpoints before learning-rate decay; filled markers are after it. Gray diamonds are final models trained on 11T and 18T tokens.}
  \label{fig:peers}
\end{figure}

Table~\ref{tab:base} and Figure~\ref{fig:peers} compare our base checkpoints with Pythia-1B \citep{biderman2023pythia} and OLMo-1B \citep{groeneveld2024olmo} checkpoints at similar token counts, all scored with the same harness. At about 46--47B tokens our final base model scores above both on HellaSwag, ARC-Easy, ARC-Challenge, WinoGrande, LAMBADA, HumanEval, MBPP and SQuAD, and is level on PIQA (67.9 against 68.0 for OLMo-1B). GSM8K is near zero for all three and shows nothing.

Our final checkpoints come at the end of a learning-rate decay, while the peer checkpoints are taken mid-run at a high learning rate; Section~\ref{sec:anneal} shows how much decay alone can change these scores. As a control, the 681M model at step 65{,}000 (34.1B tokens, never decayed) can be compared with Pythia-1B at 39.8B tokens. It still scores higher on ARC-Easy, LAMBADA, HumanEval, MBPP and SQuAD, slightly higher on ARC-Challenge (26.8 against 25.1), is level on WinoGrande, and scores lower on HellaSwag and PIQA. Part of the lead therefore does not depend on the final decay. The 1.084B model at step 10{,}000 is a weaker control, because it was grown from an annealed model.

Our mix contained 13.0B tokens of Python and 8.3B of math, against at most 3.5B of code and about 0.6B of math for Pythia \citep{gao2020pile} and at most 6.2B of code for OLMo \citep{soldaini2024dolma} at the same point. The code, math and passage-grounded QA comparisons are therefore partly in-domain for us, and should be read separately from the commonsense tasks. Pythia-1B's final model, trained on 300B tokens, scores higher than our base model only on HellaSwag, PIQA and LAMBADA. SmolLM2-1.7B and Qwen2.5-1.5B, trained on 11T and 18T tokens, are far ahead on every task except SQuAD.

\begin{table}[htbp]
  \centering
  \small
  \caption{Base models, zero-shot. Tokens in billions. HS: HellaSwag; ARC-E/C: ARC-Easy/Challenge; Wino: WinoGrande; LAMB: LAMBADA; HE: HumanEval pass@1; GSM: GSM8K; SQuAD: SQuAD~v2 answerable F1.}
  \label{tab:base}
  \setlength{\tabcolsep}{3.2pt}
  \resizebox{\linewidth}{!}{%
  \begin{tabular}{lrrrrrrrrrrr}
    \toprule
    Model & Tokens & HS & ARC-E & ARC-C & PIQA & Wino & LAMB & HE & MBPP & GSM & SQuAD \\
    \midrule
    Ours, 681M, before decay & 34.1 & 33.9 & 51.0 & 26.8 & 63.4 & 51.8 & 54.2 & 11.0 & 7.0 & 0.9 & 33.4 \\
    Ours, 681M, after decay & 39.8 & 39.9 & 54.2 & 29.3 & 67.2 & 54.1 & 45.5 & 16.5 & 18.0 & 26.7 & 52.5 \\
    Ours, 1.084B, before decay & 45.1 & 37.9 & 53.8 & 29.6 & 65.8 & 52.4 & 53.1 & 15.2 & 11.8 & 2.5 & 45.0 \\
    Ours, 1.084B, final base & 46.6 & 42.3 & 55.7 & 28.4 & 67.9 & 56.4 & 52.4 & 13.4 & 14.2 & 1.5 & 61.2 \\
    \midrule
    Pythia-1B, step 19,000 & 39.8 & 38.4 & 45.2 & 25.1 & 66.9 & 51.8 & 45.6 & 0.0 & 0.4 & 1.7 & 6.7 \\
    Pythia-1B, step 22,000 & 46.1 & 38.5 & 45.1 & 25.9 & 66.6 & 51.7 & 45.9 & 1.2 & 1.2 & 1.2 & 7.6 \\
    OLMo-1B, step 11,000 & 46.1 & 38.8 & 42.8 & 24.8 & 68.0 & 52.3 & 33.8 & 0.6 & 0.0 & 0.3 & 6.7 \\
    \midrule
    Pythia-1B, final & 300 & 47.1 & 49.1 & 26.9 & 69.8 & 53.3 & 55.9 & 4.3 & 1.4 & 1.6 & 18.8 \\
    SmolLM2-1.7B, final & $\sim$11{,}000 & 71.3 & 73.2 & 47.3 & 77.5 & 66.4 & 67.4 & 23.2 & 33.6 & 29.7 & 48.3 \\
    Qwen2.5-1.5B, final & 18{,}000 & 67.9 & 71.9 & 45.2 & 76.1 & 63.2 & 62.1 & 37.8 & 40.2 & 61.3 & 60.9 \\
    \bottomrule
  \end{tabular}}
\end{table}

\subsection{Chat model}
\label{sec:chat}

Table~\ref{tab:chat} places the chat model among open instruction-tuned models of 1.1--1.7B parameters, all run in our harness with greedy decoding. It is second on BFCL, behind Qwen2.5-1.5B-Instruct, and close to it on SQuAD. It scores above Qwen2.5 and SmolLM2 on IFEval, but that gain is in-distribution (Section~\ref{sec:sft}) and it scores lowest of all on IFBench. It is well behind the larger-budget models on code and GSM8K. The peers were pretrained on about 60 to 390 times more tokens (TinyLlama about 3T, OLMo~2 about 4T, SmolLM2 about 11T, Qwen2.5 18T), so the table shows where the model stands, not a comparison of recipes.

\begin{table}[htbp]
  \centering
  \small
  \caption{Chat models, greedy decoding. BFCL: simple and live-simple categories with a reimplemented checker, so scores are comparable only within this table. IFEval and IFBench: prompt-level strict accuracy. GSM8K is in-domain for our model.}
  \label{tab:chat}
  \setlength{\tabcolsep}{4pt}
  \begin{tabular}{lrrrrrrr}
    \toprule
    Model & BFCL & IFEval & IFBench & HumanEval & MBPP & GSM8K & SQuAD \\
    \midrule
    Rootstock-1B-chat (SFT2b + RL) & 71.1 & 54.3 & 6.7 & 18.3 & 19.4 & 19.1 & 74.7 \\
    SFT2b (before RL) & 70.5 & 51.9 & 6.7 & 16.5 & 20.0 & 17.4 & 75.2 \\
    \midrule
    Qwen2.5-1.5B-Instruct & 78.3 & 42.0 & 17.0 & 52.4 & 42.4 & 65.9 & 77.7 \\
    SmolLM2-1.7B-Instruct & 64.4 & 48.4 & 14.7 & 36.0 & 37.0 & 44.4 & 50.1 \\
    OLMo-2-0425-1B-Instruct & 42.9 & 64.7 & 19.7 & 26.2 & 13.6 & 67.7 & 70.4 \\
    TinyLlama-1.1B-Chat & 9.1 & 12.4 & 9.7 & 9.1 & 9.6 & 1.9 & 18.0 \\
    \bottomrule
  \end{tabular}
\end{table}

\subsection{Compute and energy}
\label{sec:compute}

\begin{figure}[htbp]
  \centering
  \includegraphics[width=\linewidth]{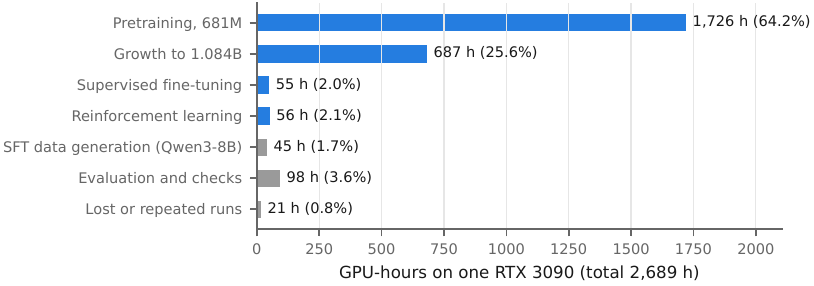}
  \caption{GPU-hours by stage. Blue bars are training; gray bars are supporting work. Growth includes the 41\,h operator probe. Tokenizer training and corpus building ran on the CPU.}
  \label{fig:compute}
\end{figure}

The project used 2{,}689 GPU-hours (Figure~\ref{fig:compute}). Pretraining and growth took 90\%; post-training, its data generation and all evaluation took the rest. Training runs performed $2.82\times10^{20}$ model FLOPs, counting $6N + 12 L d T$ per token for $N$ parameters, $L$ layers, width $d$ and sequence length $T$ \citep{kaplan2020scaling,chowdhery2022palm}, a sustained 32\,TFLOPS over the training hours. Applying the metered 575.8\,W to every GPU-hour gives about 1{,}548\,kWh; evaluation and RL probably drew less, so this is an upper estimate. Lost or repeated work (an aborted first run, an accidental restart, and steps redone after an interruption) cost 21\,h (0.8\%).

\section{Limitations}
\label{sec:limits}

Every run used one seed, and we ran no data ablations, so neither the data choices nor the growth operator can be credited with the results. The chat model was selected on the test sets we report. Contamination checks are incomplete: no GSM8K test question appears verbatim in the 681M model's pretraining corpora, but the growth corpora were not checked, and we have no check of HumanEval or MBPP against any pretraining corpus; the tokenized corpora have since been deleted, so a check now would require rebuilding them. Our BFCL checker is a reimplementation. The model covers English and Python only and received no safety training or evaluation.

\section{Related work}
\label{sec:related}

\paragraph{Small open models.} Pythia \citep{biderman2023pythia} is a suite of 16 models trained on the Pile \citep{gao2020pile} in a fixed order, with 154 public checkpoints per model; those intermediate checkpoints make our matched-token comparison possible. OLMo \citep{groeneveld2024olmo} also released its training data, Dolma \citep{soldaini2024dolma}, and its training and evaluation code. OLMo~2 \citep{olmo2024olmo2} added specialized data during the annealing phase of pretraining and ended post-training with RL on verifiable rewards, the two stages closest to our anneal and RL stages. TinyLlama \citep{zhang2024tinyllama} trained a 1.1B model on about 3T tokens, roughly three epochs of a 1T-token dataset. More recent small models train for much longer: the 1.7B SmolLM2 on about 11T tokens, in stages whose mix was adjusted by hand from the results of the previous stage \citep{allal2025smollm2}, and Qwen2.5 on 18T \citep{qwen2024qwen25}. MiniCPM \citep{hu2024minicpm} introduced the warmup--stable--decay schedule that our pretraining follows. Our recipe borrows from these models, and the main difference is the budget. We compare with Pythia and OLMo checkpoints at matched token counts instead of with the final releases above, which saw 6 to 390 times more data than our model.

\paragraph{Data quality.} FineWeb \citep{penedo2024fineweb} documents ablations of its deduplication and filtering choices, and its educational subset, FineWeb-Edu, improved knowledge and reasoning benchmarks such as MMLU and ARC. Nemotron-CC \citep{su2024nemotroncc} kept more of the web by combining an ensemble of quality classifiers with synthetic rephrasing, in place of aggressive filtering that discards about 90\% of the data; its high-quality subset improved MMLU for 8B models trained on 1T tokens. We used that high-quality tier. SwallowCode \citep{fujii2025swallow} rewrites Python files from The Stack~v2 with an LLM instead of discarding the weak ones, and in its ablations the rewriting stage gave the largest gain; we used its second release. In controlled experiments, \citet{liu2025midtraining} found that specialized data added in an intermediate phase helps most for domains far from general web text, such as code and math, and that data introduced late needs a lower mixture weight. Our anneal mix is an instance of this practice, though we did not vary its timing or weight. These studies ran the controlled comparisons that justify choosing such sources. We did not repeat them at our scale, so our results show what the chosen data produced, not that it beat an alternative.

\paragraph{Learning-rate decay.} \citet{hagele2024scaling} showed that a constant learning rate followed by a cooldown scales as predictably as a cosine schedule, and that the benefit of a longer cooldown levels off at about 20\% of training. \citet{bergsma2025straight} found that linear decay to zero beats the common decay to 10\% of the peak rate, by more as the dataset grows. \citet{tissue2024annealing} fit the loss curve with a power law in the area under the learning-rate curve minus a term that grows with the annealing area, and \citet{wang2025annealing} study how good annealing settings transfer from small models to large ones. These papers measure loss. Figure~\ref{fig:ladder} adds generative task scores at intermediate checkpoints of one run, where the scores stayed flat for the last 10{,}000 constant-rate steps and rose during the decay.

\paragraph{Overtraining and fine-tuning.} \citet{springer2025overtrained} found that OLMo-1B pretrained on 3T tokens scored over 2\% worse on several benchmarks after instruction tuning than its 2.3T-token checkpoint, and named this catastrophic overtraining. \citet{rofin2026overtraining} link it to learning-rate decay, which sharpens the pretrained model and so increases forgetting during SFT. Our model was trained on far fewer tokens than the 3T at which the effect was observed. We kept a checkpoint from before the 681M model's decay but did not fine-tune it, so we cannot say whether the effect is present at our scale. Training small models well past the compute-optimal point is justified once inference cost is counted \citep{sardana2024beyond,roberts2026testtime}, and scaling laws stay predictable in that regime \citep{gadre2024overtraining}.

\paragraph{Model growth.} \citet{du2024stacking} compared four growth operators in pretraining and found depthwise stacking the best of them, reaching the loss of a 7B model trained from scratch on 300B tokens with 194B. SOLAR \citep{kim2023solar} scaled a model in depth by duplicating and stacking its layers, followed by continued pretraining. LLaMA~Pro \citep{wu2024llamapro} inserted copied blocks and trained only those on new code and math data, to add skills without forgetting old ones; we used its initialization but trained every layer. Later methods predict the new layers' parameters with a learned network \citep{yang2025lesa}, align neurons between adjacent layers before fusing them \citep{cao2025otdus}, or examine why gradual growth makes better use of depth \citep{kapl2025depthgrown}. \citet{bu2025depth} analyze initialization and learning-rate choices for depth expansion and report that zero-initialized new layers can hinder feature learning, which is evidence against the operator we chose. \citet{wang2025orthogonal} report 10.6\% higher accuracy than training from scratch with the same extra compute, but for mixture-of-experts models grown in both depth and width, up to 70B parameters; that result says little about dense growth at our scale.

\paragraph{Reinforcement learning with verifiable rewards.} GRPO \citep{shao2024deepseekmath} is a variant of PPO that scores each sample against the other samples drawn for the same prompt, which removes PPO's value model. Tülu~3 \citep{lambert2024tulu3} introduced RL with verifiable rewards as part of a fully open post-training recipe. \citet{liu2025drgrpo} identified a bias in GRPO's normalization that lengthens responses, especially incorrect ones, and DAPO \citep{yu2025dapo} described further changes for large-scale RL; we used parts of both (Section~\ref{sec:rl}). All of these papers train models of 7B parameters or more. \citet{malladi2026tailsft} argue that RL works best on an already capable model, and show that SFT checkpoints with higher pass@16 make better starting points for GRPO. In our run RL clearly changed only the agent test, which is consistent with that view at 1B, though we did not test it.

\section{Conclusion}
\label{sec:conclusion}

One RTX~3090 and 2{,}689 GPU-hours produced a 1.084B base model that, at about 46.6B training tokens, scores above Pythia-1B and OLMo-1B checkpoints with the same token count on eight of ten tasks, and a chat model close to Qwen2.5-1.5B-Instruct on function calling and passage-grounded question answering. The chat model remains well behind open models trained on tens to hundreds of times more data on math, code and unseen instruction constraints. We chose high-quality data sources at every stage, but with one seed per run and no data ablations, these results show what our choices produced, not which of them mattered.

A few observations from the run may help others working on a similar budget. Generative scores stayed flat for the last 10{,}000 constant-rate steps and rose only during learning-rate decay, so checkpoints taken before a decay understate what a run has learned. Growing the annealed 681M model in depth cost about 690 GPU-hours; the grown model ended above the 681M model on SQuAD and on five of the six commonsense and language tasks, but below it on ARC-Challenge, MBPP, HumanEval and GSM8K, and we did not compare growth with training the larger model from scratch. RL with verifiable rewards clearly improved only the agent test at this scale. A KL limit did not protect held-out quality, while gates on held-out metrics, fixed before the run and checked at each evaluated checkpoint, rejected every checkpoint of the run that drifted.

\section*{Use of AI tools}

The author used a generative AI language model (Anthropic's Claude) to assist with drafting and editing the manuscript and with writing training, evaluation, analysis and figure-generation code. All AI-assisted output, including every claim, numerical result, and reference, was reviewed and verified by the author, who takes full responsibility for the content of this paper.

\bibliographystyle{plainnat}
\bibliography{../references}

\begin{thebibliography}{68}
\providecommand{\natexlab}[1]{#1}
\providecommand{\url}[1]{\texttt{#1}}
\expandafter\ifx\csname urlstyle\endcsname\relax
  \providecommand{\doi}[1]{doi: #1}\else
  \providecommand{\doi}{doi: \begingroup \urlstyle{rm}\Url}\fi

\bibitem[Ainslie et~al.(2023)Ainslie, Lee-Thorp, de~Jong, Zemlyanskiy, Lebrón,
  and Sanghai]{ainslie2023gqa}
Joshua Ainslie, James Lee-Thorp, Michiel de~Jong, Yury Zemlyanskiy, Federico
  Lebrón, and Sumit Sanghai.
\newblock {GQA: Training Generalized Multi-Query Transformer Models from
  Multi-Head Checkpoints}, 2023.
\newblock URL \url{https://arxiv.org/abs/2305.13245}.

\bibitem[Allal et~al.(2025)Allal, Lozhkov, Bakouch, Blázquez, Penedo,
  Tunstall, Marafioti, Kydlíček, Lajarín, Srivastav, Lochner, Fahlgren,
  Nguyen, Fourrier, Burtenshaw, Larcher, Zhao, Zakka, Morlon, Raffel, von
  Werra, and Wolf]{allal2025smollm2}
Loubna~Ben Allal, Anton Lozhkov, Elie Bakouch, Gabriel~Martín Blázquez,
  Guilherme Penedo, Lewis Tunstall, Andrés Marafioti, Hynek Kydlíček,
  Agustín~Piqueres Lajarín, Vaibhav Srivastav, Joshua Lochner, Caleb
  Fahlgren, Xuan-Son Nguyen, Clémentine Fourrier, Ben Burtenshaw, Hugo
  Larcher, Haojun Zhao, Cyril Zakka, Mathieu Morlon, Colin Raffel, Leandro von
  Werra, and Thomas Wolf.
\newblock {SmolLM2: When Smol Goes Big -- Data-Centric Training of a Small
  Language Model}, 2025.
\newblock URL \url{https://arxiv.org/abs/2502.02737}.

\bibitem[Austin et~al.(2021)Austin, Odena, Nye, Bosma, Michalewski, Dohan,
  Jiang, Cai, Terry, Le, and Sutton]{austin2021mbpp}
Jacob Austin, Augustus Odena, Maxwell Nye, Maarten Bosma, Henryk Michalewski,
  David Dohan, Ellen Jiang, Carrie Cai, Michael Terry, Quoc Le, and Charles
  Sutton.
\newblock {Program Synthesis with Large Language Models}, 2021.
\newblock URL \url{https://arxiv.org/abs/2108.07732}.

\bibitem[Bergsma et~al.(2025)Bergsma, Dey, Gosal, Gray, Soboleva, and
  Hestness]{bergsma2025straight}
Shane Bergsma, Nolan Dey, Gurpreet Gosal, Gavia Gray, Daria Soboleva, and Joel
  Hestness.
\newblock {Straight to Zero: Why Linearly Decaying the Learning Rate to Zero
  Works Best for LLMs}, 2025.
\newblock URL \url{https://arxiv.org/abs/2502.15938}.

\bibitem[Biderman et~al.(2023)Biderman, Schoelkopf, Anthony, Bradley, O'Brien,
  Hallahan, Khan, Purohit, Prashanth, Raff, Skowron, Sutawika, and van~der
  Wal]{biderman2023pythia}
Stella Biderman, Hailey Schoelkopf, Quentin Anthony, Herbie Bradley, Kyle
  O'Brien, Eric Hallahan, Mohammad~Aflah Khan, Shivanshu Purohit, USVSN~Sai
  Prashanth, Edward Raff, Aviya Skowron, Lintang Sutawika, and Oskar van~der
  Wal.
\newblock {Pythia: A Suite for Analyzing Large Language Models Across Training
  and Scaling}, 2023.
\newblock URL \url{https://arxiv.org/abs/2304.01373}.

\bibitem[Bisk et~al.(2019)Bisk, Zellers, Bras, Gao, and Choi]{bisk2020piqa}
Yonatan Bisk, Rowan Zellers, Ronan~Le Bras, Jianfeng Gao, and Yejin Choi.
\newblock {PIQA: Reasoning about Physical Commonsense in Natural Language},
  2019.
\newblock URL \url{https://arxiv.org/abs/1911.11641}.

\bibitem[Bu(2025)]{bu2025depth}
Zhiqi Bu.
\newblock {Scaling depth capacity via zero/one-layer model expansion}, 2025.
\newblock URL \url{https://arxiv.org/abs/2511.04981}.

\bibitem[Cao et~al.(2025)Cao, Wang, and Aletras]{cao2025otdus}
Mingzi Cao, Xi~Wang, and Nikolaos Aletras.
\newblock {Optimal Transport Depth Up-Scaling}, 2025.
\newblock URL \url{https://arxiv.org/abs/2508.08011}.

\bibitem[Chen et~al.(2021)Chen, Tworek, Jun, Yuan, de~Oliveira~Pinto, Kaplan,
  Edwards, Burda, Joseph, Brockman, Ray, Puri, Krueger, Petrov, Khlaaf, Sastry,
  Mishkin, Chan, Gray, Ryder, Pavlov, Power, Kaiser, Bavarian, Winter, Tillet,
  Such, Cummings, Plappert, Chantzis, Barnes, Herbert-Voss, Guss, Nichol,
  Paino, Tezak, Tang, Babuschkin, Balaji, Jain, Saunders, Hesse, Carr, Leike,
  Achiam, Misra, Morikawa, Radford, Knight, Brundage, Murati, Mayer, Welinder,
  McGrew, Amodei, McCandlish, Sutskever, and Zaremba]{chen2021humaneval}
Mark Chen, Jerry Tworek, Heewoo Jun, Qiming Yuan, Henrique~Ponde
  de~Oliveira~Pinto, Jared Kaplan, Harri Edwards, Yuri Burda, Nicholas Joseph,
  Greg Brockman, Alex Ray, Raul Puri, Gretchen Krueger, Michael Petrov, Heidy
  Khlaaf, Girish Sastry, Pamela Mishkin, Brooke Chan, Scott Gray, Nick Ryder,
  Mikhail Pavlov, Alethea Power, Lukasz Kaiser, Mohammad Bavarian, Clemens
  Winter, Philippe Tillet, Felipe~Petroski Such, Dave Cummings, Matthias
  Plappert, Fotios Chantzis, Elizabeth Barnes, Ariel Herbert-Voss,
  William~Hebgen Guss, Alex Nichol, Alex Paino, Nikolas Tezak, Jie Tang, Igor
  Babuschkin, Suchir Balaji, Shantanu Jain, William Saunders, Christopher
  Hesse, Andrew~N. Carr, Jan Leike, Josh Achiam, Vedant Misra, Evan Morikawa,
  Alec Radford, Matthew Knight, Miles Brundage, Mira Murati, Katie Mayer, Peter
  Welinder, Bob McGrew, Dario Amodei, Sam McCandlish, Ilya Sutskever, and
  Wojciech Zaremba.
\newblock {Evaluating Large Language Models Trained on Code}, 2021.
\newblock URL \url{https://arxiv.org/abs/2107.03374}.

\bibitem[Chowdhery et~al.(2022)Chowdhery, Narang, Devlin, Bosma, Mishra,
  Roberts, Barham, Chung, Sutton, Gehrmann, Schuh, Shi, Tsvyashchenko, Maynez,
  Rao, Barnes, Tay, Shazeer, Prabhakaran, Reif, Du, Hutchinson, Pope, Bradbury,
  Austin, Isard, Gur-Ari, Yin, Duke, Levskaya, Ghemawat, Dev, Michalewski,
  Garcia, Misra, Robinson, Fedus, Zhou, Ippolito, Luan, Lim, Zoph, Spiridonov,
  Sepassi, Dohan, Agrawal, Omernick, Dai, Pillai, Pellat, Lewkowycz, Moreira,
  Child, Polozov, Lee, Zhou, Wang, Saeta, Diaz, Firat, Catasta, Wei,
  Meier-Hellstern, Eck, Dean, Petrov, and Fiedel]{chowdhery2022palm}
Aakanksha Chowdhery, Sharan Narang, Jacob Devlin, Maarten Bosma, Gaurav Mishra,
  Adam Roberts, Paul Barham, Hyung~Won Chung, Charles Sutton, Sebastian
  Gehrmann, Parker Schuh, Kensen Shi, Sasha Tsvyashchenko, Joshua Maynez,
  Abhishek Rao, Parker Barnes, Yi~Tay, Noam Shazeer, Vinodkumar Prabhakaran,
  Emily Reif, Nan Du, Ben Hutchinson, Reiner Pope, James Bradbury, Jacob
  Austin, Michael Isard, Guy Gur-Ari, Pengcheng Yin, Toju Duke, Anselm
  Levskaya, Sanjay Ghemawat, Sunipa Dev, Henryk Michalewski, Xavier Garcia,
  Vedant Misra, Kevin Robinson, Liam Fedus, Denny Zhou, Daphne Ippolito, David
  Luan, Hyeontaek Lim, Barret Zoph, Alexander Spiridonov, Ryan Sepassi, David
  Dohan, Shivani Agrawal, Mark Omernick, Andrew~M. Dai,
  Thanumalayan~Sankaranarayana Pillai, Marie Pellat, Aitor Lewkowycz, Erica
  Moreira, Rewon Child, Oleksandr Polozov, Katherine Lee, Zongwei Zhou, Xuezhi
  Wang, Brennan Saeta, Mark Diaz, Orhan Firat, Michele Catasta, Jason Wei,
  Kathy Meier-Hellstern, Douglas Eck, Jeff Dean, Slav Petrov, and Noah Fiedel.
\newblock {PaLM: Scaling Language Modeling with Pathways}, 2022.
\newblock URL \url{https://arxiv.org/abs/2204.02311}.

\bibitem[Clark et~al.(2018)Clark, Cowhey, Etzioni, Khot, Sabharwal, Schoenick,
  and Tafjord]{clark2018arc}
Peter Clark, Isaac Cowhey, Oren Etzioni, Tushar Khot, Ashish Sabharwal, Carissa
  Schoenick, and Oyvind Tafjord.
\newblock {Think you have Solved Question Answering? Try ARC, the AI2 Reasoning
  Challenge}, 2018.
\newblock URL \url{https://arxiv.org/abs/1803.05457}.

\bibitem[Cobbe et~al.(2021)Cobbe, Kosaraju, Bavarian, Chen, Jun, Kaiser,
  Plappert, Tworek, Hilton, Nakano, Hesse, and Schulman]{cobbe2021gsm8k}
Karl Cobbe, Vineet Kosaraju, Mohammad Bavarian, Mark Chen, Heewoo Jun, Lukasz
  Kaiser, Matthias Plappert, Jerry Tworek, Jacob Hilton, Reiichiro Nakano,
  Christopher Hesse, and John Schulman.
\newblock {Training Verifiers to Solve Math Word Problems}, 2021.
\newblock URL \url{https://arxiv.org/abs/2110.14168}.

\bibitem[Dehghani et~al.(2023)Dehghani, Djolonga, Mustafa, Padlewski, Heek,
  Gilmer, Steiner, Caron, Geirhos, Alabdulmohsin, Jenatton, Beyer, Tschannen,
  Arnab, Wang, Riquelme, Minderer, Puigcerver, Evci, Kumar, van Steenkiste,
  Elsayed, Mahendran, Yu, Oliver, Huot, Bastings, Collier, Gritsenko, Birodkar,
  Vasconcelos, Tay, Mensink, Kolesnikov, Pavetić, Tran, Kipf, Lučić, Zhai,
  Keysers, Harmsen, and Houlsby]{dehghani2023vit22b}
Mostafa Dehghani, Josip Djolonga, Basil Mustafa, Piotr Padlewski, Jonathan
  Heek, Justin Gilmer, Andreas Steiner, Mathilde Caron, Robert Geirhos, Ibrahim
  Alabdulmohsin, Rodolphe Jenatton, Lucas Beyer, Michael Tschannen, Anurag
  Arnab, Xiao Wang, Carlos Riquelme, Matthias Minderer, Joan Puigcerver, Utku
  Evci, Manoj Kumar, Sjoerd van Steenkiste, Gamaleldin~F. Elsayed, Aravindh
  Mahendran, Fisher Yu, Avital Oliver, Fantine Huot, Jasmijn Bastings,
  Mark~Patrick Collier, Alexey Gritsenko, Vighnesh Birodkar, Cristina
  Vasconcelos, Yi~Tay, Thomas Mensink, Alexander Kolesnikov, Filip Pavetić,
  Dustin Tran, Thomas Kipf, Mario Lučić, Xiaohua Zhai, Daniel Keysers,
  Jeremiah Harmsen, and Neil Houlsby.
\newblock {Scaling Vision Transformers to 22 Billion Parameters}, 2023.
\newblock URL \url{https://arxiv.org/abs/2302.05442}.

\bibitem[Dettmers et~al.(2021)Dettmers, Lewis, Shleifer, and
  Zettlemoyer]{dettmers2021adam8bit}
Tim Dettmers, Mike Lewis, Sam Shleifer, and Luke Zettlemoyer.
\newblock {8-bit Optimizers via Block-wise Quantization}, 2021.
\newblock URL \url{https://arxiv.org/abs/2110.02861}.

\bibitem[Du et~al.(2024)Du, Luo, Qiu, Huang, Shen, Cheng, Guo, and
  Fu]{du2024stacking}
Wenyu Du, Tongxu Luo, Zihan Qiu, Zeyu Huang, Yikang Shen, Reynold Cheng, Yike
  Guo, and Jie Fu.
\newblock {Stacking Your Transformers: A Closer Look at Model Growth for
  Efficient LLM Pre-Training}, 2024.
\newblock URL \url{https://arxiv.org/abs/2405.15319}.

\bibitem[Fujii et~al.(2025)Fujii, Tajima, Mizuki, Kawamura, Shimada, Shiotani,
  Saito, Oi, Nakamura, Okamoto, Ishida, Hattori, Ma, Takamura, Yokota, Sakuma,
  and Okazaki]{fujii2025swallow}
Kazuki Fujii, Yukito Tajima, Sakae Mizuki, Masaki Kawamura, Hinari Shimada,
  Taihei Shiotani, Koshiro Saito, Masanari Oi, Taishi Nakamura, Takumi Okamoto,
  Shigeki Ishida, Kakeru Hattori, Youmi Ma, Hiroya Takamura, Rio Yokota, Jun
  Sakuma, and Naoaki Okazaki.
\newblock {Rewriting Pre-Training Data Boosts LLM Performance in Math and
  Code}, 2025.
\newblock URL \url{https://arxiv.org/abs/2505.02881}.

\bibitem[Gadre et~al.(2024)Gadre, Smyrnis, Shankar, Gururangan, Wortsman, Shao,
  Mercat, Fang, Li, Keh, Xin, Nezhurina, Vasiljevic, Jitsev, Soldaini, Dimakis,
  Ilharco, Koh, Song, Kollar, Carmon, Dave, Heckel, Muennighoff, and
  Schmidt]{gadre2024overtraining}
Samir~Yitzhak Gadre, Georgios Smyrnis, Vaishaal Shankar, Suchin Gururangan,
  Mitchell Wortsman, Rulin Shao, Jean Mercat, Alex Fang, Jeffrey Li, Sedrick
  Keh, Rui Xin, Marianna Nezhurina, Igor Vasiljevic, Jenia Jitsev, Luca
  Soldaini, Alexandros~G. Dimakis, Gabriel Ilharco, Pang~Wei Koh, Shuran Song,
  Thomas Kollar, Yair Carmon, Achal Dave, Reinhard Heckel, Niklas Muennighoff,
  and Ludwig Schmidt.
\newblock {Language models scale reliably with over-training and on downstream
  tasks}, 2024.
\newblock URL \url{https://arxiv.org/abs/2403.08540}.

\bibitem[Gao et~al.(2020)Gao, Biderman, Black, Golding, Hoppe, Foster, Phang,
  He, Thite, Nabeshima, Presser, and Leahy]{gao2020pile}
Leo Gao, Stella Biderman, Sid Black, Laurence Golding, Travis Hoppe, Charles
  Foster, Jason Phang, Horace He, Anish Thite, Noa Nabeshima, Shawn Presser,
  and Connor Leahy.
\newblock {The Pile: An 800GB Dataset of Diverse Text for Language Modeling},
  2020.
\newblock URL \url{https://arxiv.org/abs/2101.00027}.

\bibitem[Gao et~al.(2024)Gao, Tow, Abbasi, Biderman, Black, DiPofi, Foster,
  Golding, Hsu, Le~Noac'h, Li, McDonell, Muennighoff, Ociepa, Phang, Reynolds,
  Schoelkopf, Skowron, Sutawika, Tang, Thite, Wang, Wang, and Zou]{evalharness}
Leo Gao, Jonathan Tow, Baber Abbasi, Stella Biderman, Sid Black, Anthony
  DiPofi, Charles Foster, Laurence Golding, Jeffrey Hsu, Alain Le~Noac'h,
  Haonan Li, Kyle McDonell, Niklas Muennighoff, Chris Ociepa, Jason Phang,
  Laria Reynolds, Hailey Schoelkopf, Aviya Skowron, Lintang Sutawika, Eric
  Tang, Anish Thite, Ben Wang, Kevin Wang, and Andy Zou.
\newblock {The Language Model Evaluation Harness}, July 2024.
\newblock URL \url{https://zenodo.org/records/12608602}.
\newblock The version used in this work is 0.4.11.

\bibitem[Groeneveld et~al.(2024)Groeneveld, Beltagy, Walsh, Bhagia, Kinney,
  Tafjord, Jha, Ivison, Magnusson, Wang, Arora, Atkinson, Authur, Chandu,
  Cohan, Dumas, Elazar, Gu, Hessel, Khot, Merrill, Morrison, Muennighoff, Naik,
  Nam, Peters, Pyatkin, Ravichander, Schwenk, Shah, Smith, Strubell, Subramani,
  Wortsman, Dasigi, Lambert, Richardson, Zettlemoyer, Dodge, Lo, Soldaini,
  Smith, and Hajishirzi]{groeneveld2024olmo}
Dirk Groeneveld, Iz~Beltagy, Pete Walsh, Akshita Bhagia, Rodney Kinney, Oyvind
  Tafjord, Ananya~Harsh Jha, Hamish Ivison, Ian Magnusson, Yizhong Wang, Shane
  Arora, David Atkinson, Russell Authur, Khyathi~Raghavi Chandu, Arman Cohan,
  Jennifer Dumas, Yanai Elazar, Yuling Gu, Jack Hessel, Tushar Khot, William
  Merrill, Jacob Morrison, Niklas Muennighoff, Aakanksha Naik, Crystal Nam,
  Matthew~E. Peters, Valentina Pyatkin, Abhilasha Ravichander, Dustin Schwenk,
  Saurabh Shah, Will Smith, Emma Strubell, Nishant Subramani, Mitchell
  Wortsman, Pradeep Dasigi, Nathan Lambert, Kyle Richardson, Luke Zettlemoyer,
  Jesse Dodge, Kyle Lo, Luca Soldaini, Noah~A. Smith, and Hannaneh Hajishirzi.
\newblock {OLMo: Accelerating the Science of Language Models}, 2024.
\newblock URL \url{https://arxiv.org/abs/2402.00838}.

\bibitem[Henry et~al.(2020)Henry, Dachapally, Pawar, and Chen]{henry2020qknorm}
Alex Henry, Prudhvi~Raj Dachapally, Shubham Pawar, and Yuxuan Chen.
\newblock {Query-Key Normalization for Transformers}, 2020.
\newblock URL \url{https://arxiv.org/abs/2010.04245}.

\bibitem[Hu et~al.(2024)Hu, Tu, Han, He, Cui, Long, Zheng, Fang, Huang, Zhao,
  Zhang, Thai, Zhang, Wang, Yao, Zhao, Zhou, Cai, Zhai, Ding, Jia, Zeng, Li,
  Liu, and Sun]{hu2024minicpm}
Shengding Hu, Yuge Tu, Xu~Han, Chaoqun He, Ganqu Cui, Xiang Long, Zhi Zheng,
  Yewei Fang, Yuxiang Huang, Weilin Zhao, Xinrong Zhang, Zheng~Leng Thai,
  Kaihuo Zhang, Chongyi Wang, Yuan Yao, Chenyang Zhao, Jie Zhou, Jie Cai,
  Zhongwu Zhai, Ning Ding, Chao Jia, Guoyang Zeng, Dahai Li, Zhiyuan Liu, and
  Maosong Sun.
\newblock {MiniCPM: Unveiling the Potential of Small Language Models with
  Scalable Training Strategies}, 2024.
\newblock URL \url{https://arxiv.org/abs/2404.06395}.

\bibitem[Hägele et~al.(2024)Hägele, Bakouch, Kosson, Allal, Werra, and
  Jaggi]{hagele2024scaling}
Alexander Hägele, Elie Bakouch, Atli Kosson, Loubna~Ben Allal, Leandro~Von
  Werra, and Martin Jaggi.
\newblock {Scaling Laws and Compute-Optimal Training Beyond Fixed Training
  Durations}, 2024.
\newblock URL \url{https://arxiv.org/abs/2405.18392}.

\bibitem[Jordan et~al.(2024)Jordan, Jin, Boza, You, Cesista, Newhouse, and
  Bernstein]{jordan2024muon}
Keller Jordan, Yuchen Jin, Vlado Boza, Jiacheng You, Franz Cesista, Laker
  Newhouse, and Jeremy Bernstein.
\newblock {Muon: An optimizer for hidden layers in neural networks}, 2024.
\newblock URL \url{https://kellerjordan.github.io/posts/muon/}.

\bibitem[Kapl et~al.(2025)Kapl, Angelis, Höppe, Maile, von Oswald, Scherrer,
  and Bauer]{kapl2025depthgrown}
Ferdinand Kapl, Emmanouil Angelis, Tobias Höppe, Kaitlin Maile, Johannes von
  Oswald, Nino Scherrer, and Stefan Bauer.
\newblock {Do Depth-Grown Models Overcome the Curse of Depth? An In-Depth
  Analysis}, 2025.
\newblock URL \url{https://arxiv.org/abs/2512.08819}.

\bibitem[Kaplan et~al.(2020)Kaplan, McCandlish, Henighan, Brown, Chess, Child,
  Gray, Radford, Wu, and Amodei]{kaplan2020scaling}
Jared Kaplan, Sam McCandlish, Tom Henighan, Tom~B. Brown, Benjamin Chess, Rewon
  Child, Scott Gray, Alec Radford, Jeffrey Wu, and Dario Amodei.
\newblock {Scaling Laws for Neural Language Models}, 2020.
\newblock URL \url{https://arxiv.org/abs/2001.08361}.

\bibitem[Kim et~al.(2023)Kim, Park, Kim, Lee, Song, Kim, Kim, Kim, Lee, Kim,
  Ahn, Yang, Lee, Park, Gim, Cha, Lee, and Kim]{kim2023solar}
Dahyun Kim, Chanjun Park, Sanghoon Kim, Wonsung Lee, Wonho Song, Yunsu Kim,
  Hyeonwoo Kim, Yungi Kim, Hyeonju Lee, Jihoo Kim, Changbae Ahn, Seonghoon
  Yang, Sukyung Lee, Hyunbyung Park, Gyoungjin Gim, Mikyoung Cha, Hwalsuk Lee,
  and Sunghun Kim.
\newblock {SOLAR 10.7B: Scaling Large Language Models with Simple yet Effective
  Depth Up-Scaling}, 2023.
\newblock URL \url{https://arxiv.org/abs/2312.15166}.

\bibitem[Kim et~al.(2022)Kim, Hessel, Jiang, West, Lu, Yu, Zhou, Bras,
  Alikhani, Kim, Sap, and Choi]{kim2022soda}
Hyunwoo Kim, Jack Hessel, Liwei Jiang, Peter West, Ximing Lu, Youngjae Yu, Pei
  Zhou, Ronan~Le Bras, Malihe Alikhani, Gunhee Kim, Maarten Sap, and Yejin
  Choi.
\newblock {SODA: Million-scale Dialogue Distillation with Social Commonsense
  Contextualization}, 2022.
\newblock URL \url{https://arxiv.org/abs/2212.10465}.

\bibitem[Lambert et~al.(2024)Lambert, Morrison, Pyatkin, Huang, Ivison,
  Brahman, Miranda, Liu, Dziri, Lyu, Gu, Malik, Graf, Hwang, Yang, Bras,
  Tafjord, Wilhelm, Soldaini, Smith, Wang, Dasigi, and
  Hajishirzi]{lambert2024tulu3}
Nathan Lambert, Jacob Morrison, Valentina Pyatkin, Shengyi Huang, Hamish
  Ivison, Faeze Brahman, Lester James~V. Miranda, Alisa Liu, Nouha Dziri, Shane
  Lyu, Yuling Gu, Saumya Malik, Victoria Graf, Jena~D. Hwang, Jiangjiang Yang,
  Ronan~Le Bras, Oyvind Tafjord, Chris Wilhelm, Luca Soldaini, Noah~A. Smith,
  Yizhong Wang, Pradeep Dasigi, and Hannaneh Hajishirzi.
\newblock {Tulu 3: Pushing Frontiers in Open Language Model Post-Training},
  2024.
\newblock URL \url{https://arxiv.org/abs/2411.15124}.

\bibitem[Liu et~al.(2025{\natexlab{a}})Liu, Neubig, and
  Xiong]{liu2025midtraining}
Emmy Liu, Graham Neubig, and Chenyan Xiong.
\newblock {Midtraining Bridges Pretraining and Posttraining Distributions},
  2025{\natexlab{a}}.
\newblock URL \url{https://arxiv.org/abs/2510.14865}.

\bibitem[Liu et~al.(2024{\natexlab{a}})Liu, Huang, Zeng, Hao, Yu, Li, Wang,
  Gan, Liu, Yu, Wang, Wang, Ning, Hou, Wang, Wu, Wang, Liu, Wang, Tang, Tu,
  Shang, Jiang, Tang, Lian, Liu, and Chen]{liu2024toolace}
Weiwen Liu, Xu~Huang, Xingshan Zeng, Xinlong Hao, Shuai Yu, Dexun Li, Shuai
  Wang, Weinan Gan, Zhengying Liu, Yuanqing Yu, Zezhong Wang, Yuxian Wang,
  Wu~Ning, Yutai Hou, Bin Wang, Chuhan Wu, Xinzhi Wang, Yong Liu, Yasheng Wang,
  Duyu Tang, Dandan Tu, Lifeng Shang, Xin Jiang, Ruiming Tang, Defu Lian, Qun
  Liu, and Enhong Chen.
\newblock {ToolACE: Winning the Points of LLM Function Calling},
  2024{\natexlab{a}}.
\newblock URL \url{https://arxiv.org/abs/2409.00920}.

\bibitem[Liu et~al.(2025{\natexlab{b}})Liu, Chen, Li, Qi, Pang, Du, Lee, and
  Lin]{liu2025drgrpo}
Zichen Liu, Changyu Chen, Wenjun Li, Penghui Qi, Tianyu Pang, Chao Du, Wee~Sun
  Lee, and Min Lin.
\newblock {Understanding R1-Zero-Like Training: A Critical Perspective},
  2025{\natexlab{b}}.
\newblock URL \url{https://arxiv.org/abs/2503.20783}.

\bibitem[Liu et~al.(2024{\natexlab{b}})Liu, Hoang, Zhang, Zhu, Lan, Kokane,
  Tan, Yao, Liu, Feng, Murthy, Yang, Savarese, Niebles, Wang, Heinecke, and
  Xiong]{liu2024apigen}
Zuxin Liu, Thai Hoang, Jianguo Zhang, Ming Zhu, Tian Lan, Shirley Kokane,
  Juntao Tan, Weiran Yao, Zhiwei Liu, Yihao Feng, Rithesh Murthy, Liangwei
  Yang, Silvio Savarese, Juan~Carlos Niebles, Huan Wang, Shelby Heinecke, and
  Caiming Xiong.
\newblock {APIGen: Automated Pipeline for Generating Verifiable and Diverse
  Function-Calling Datasets}, 2024{\natexlab{b}}.
\newblock URL \url{https://arxiv.org/abs/2406.18518}.

\bibitem[Loshchilov and Hutter(2017)]{loshchilov2017adamw}
Ilya Loshchilov and Frank Hutter.
\newblock {Decoupled Weight Decay Regularization}, 2017.
\newblock URL \url{https://arxiv.org/abs/1711.05101}.

\bibitem[Malladi et~al.(2026)Malladi, Jelassi, Foster, Ash, and
  Krishnamurthy]{malladi2026tailsft}
Sadhika Malladi, Samy Jelassi, Dylan Foster, Jordan~T. Ash, and Akshay
  Krishnamurthy.
\newblock {TailSFT: Filtered Fine-Tuning Improves Post-Training Performance},
  2026.
\newblock URL \url{https://arxiv.org/abs/2608.25756}.

\bibitem[Paperno et~al.(2016)Paperno, Kruszewski, Lazaridou, Pham, Bernardi,
  Pezzelle, Baroni, Boleda, and Fernández]{paperno2016lambada}
Denis Paperno, Germán Kruszewski, Angeliki Lazaridou, Quan~Ngoc Pham,
  Raffaella Bernardi, Sandro Pezzelle, Marco Baroni, Gemma Boleda, and Raquel
  Fernández.
\newblock {The LAMBADA dataset: Word prediction requiring a broad discourse
  context}, 2016.
\newblock URL \url{https://arxiv.org/abs/1606.06031}.

\bibitem[Patil et~al.(2025)Patil, Mao, Yan, Ji, Suresh, Stoica, and
  Gonzalez]{patil2025bfcl}
Shishir~G Patil, Huanzhi Mao, Fanjia Yan, Charlie Cheng-Jie Ji, Vishnu Suresh,
  Ion Stoica, and Joseph~E. Gonzalez.
\newblock {The Berkeley Function Calling Leaderboard (BFCL): From Tool Use to
  Agentic Evaluation of Large Language Models}.
\newblock In \emph{Proceedings of the 42nd International Conference on Machine
  Learning}, volume 267 of \emph{Proceedings of Machine Learning Research},
  pages 48371--48392. PMLR, 2025.
\newblock URL \url{https://proceedings.mlr.press/v267/patil25a.html}.

\bibitem[Penedo et~al.(2024)Penedo, Kydlíček, allal, Lozhkov, Mitchell,
  Raffel, Werra, and Wolf]{penedo2024fineweb}
Guilherme Penedo, Hynek Kydlíček, Loubna~Ben allal, Anton Lozhkov, Margaret
  Mitchell, Colin Raffel, Leandro~Von Werra, and Thomas Wolf.
\newblock {The FineWeb Datasets: Decanting the Web for the Finest Text Data at
  Scale}, 2024.
\newblock URL \url{https://arxiv.org/abs/2406.17557}.

\bibitem[Pyatkin et~al.(2025)Pyatkin, Malik, Graf, Ivison, Huang, Dasigi,
  Lambert, and Hajishirzi]{pyatkin2025ifbench}
Valentina Pyatkin, Saumya Malik, Victoria Graf, Hamish Ivison, Shengyi Huang,
  Pradeep Dasigi, Nathan Lambert, and Hannaneh Hajishirzi.
\newblock {Generalizing Verifiable Instruction Following}, 2025.
\newblock URL \url{https://arxiv.org/abs/2507.02833}.

\bibitem[{Qwen Team} et~al.(2024){Qwen Team}, Qwen, Yang, Yang, Zhang, Hui,
  Zheng, Yu, Li, Liu, Huang, Wei, Lin, Yang, Tu, Zhang, Yang, Yang, Zhou, Lin,
  Dang, Lu, Bao, Yang, Yu, Li, Xue, Zhang, Zhu, Men, Lin, Li, Tang, Xia, Ren,
  Ren, Fan, Su, Zhang, Wan, Liu, Cui, Zhang, and Qiu]{qwen2024qwen25}
{Qwen Team}, Qwen, An~Yang, Baosong Yang, Beichen Zhang, Binyuan Hui, Bo~Zheng,
  Bowen Yu, Chengyuan Li, Dayiheng Liu, Fei Huang, Haoran Wei, Huan Lin, Jian
  Yang, Jianhong Tu, Jianwei Zhang, Jianxin Yang, Jiaxi Yang, Jingren Zhou,
  Junyang Lin, Kai Dang, Keming Lu, Keqin Bao, Kexin Yang, Le~Yu, Mei Li,
  Mingfeng Xue, Pei Zhang, Qin Zhu, Rui Men, Runji Lin, Tianhao Li, Tianyi
  Tang, Tingyu Xia, Xingzhang Ren, Xuancheng Ren, Yang Fan, Yang Su, Yichang
  Zhang, Yu~Wan, Yuqiong Liu, Zeyu Cui, Zhenru Zhang, and Zihan Qiu.
\newblock {Qwen2.5 Technical Report}, 2024.
\newblock URL \url{https://arxiv.org/abs/2412.15115}.

\bibitem[Rae et~al.(2019)Rae, Potapenko, Jayakumar, and Lillicrap]{rae2019pg19}
Jack~W. Rae, Anna Potapenko, Siddhant~M. Jayakumar, and Timothy~P. Lillicrap.
\newblock {Compressive Transformers for Long-Range Sequence Modelling}, 2019.
\newblock URL \url{https://arxiv.org/abs/1911.05507}.

\bibitem[Rajpurkar et~al.(2018)Rajpurkar, Jia, and Liang]{rajpurkar2018squad2}
Pranav Rajpurkar, Robin Jia, and Percy Liang.
\newblock {Know What You Don't Know: Unanswerable Questions for SQuAD}, 2018.
\newblock URL \url{https://arxiv.org/abs/1806.03822}.

\bibitem[Roberts et~al.(2026)Roberts, Cho, Gao, Huang, Wu, Orlanski, Trost,
  Buchanan, Albarghouthi, and Sala]{roberts2026testtime}
Nicholas Roberts, Sungjun Cho, Zhiqi Gao, Tzu-Heng Huang, Albert Wu, Gabriel
  Orlanski, Avi Trost, Kelly Buchanan, Aws Albarghouthi, and Frederic Sala.
\newblock {Test-Time Scaling Makes Overtraining Compute-Optimal}, 2026.
\newblock URL \url{https://arxiv.org/abs/2604.01411}.

\bibitem[Rofin et~al.(2026)Rofin, Varre, and Flammarion]{rofin2026overtraining}
Mark Rofin, Aditya Varre, and Nicolas Flammarion.
\newblock {(How) Learning Rates Regulate Catastrophic Overtraining}, 2026.
\newblock URL \url{https://arxiv.org/abs/2604.13627}.

\bibitem[Sakaguchi et~al.(2019)Sakaguchi, Bras, Bhagavatula, and
  Choi]{sakaguchi2019winogrande}
Keisuke Sakaguchi, Ronan~Le Bras, Chandra Bhagavatula, and Yejin Choi.
\newblock {WinoGrande: An Adversarial Winograd Schema Challenge at Scale},
  2019.
\newblock URL \url{https://arxiv.org/abs/1907.10641}.

\bibitem[Sardana et~al.(2023)Sardana, Portes, Doubov, and
  Frankle]{sardana2024beyond}
Nikhil Sardana, Jacob Portes, Sasha Doubov, and Jonathan Frankle.
\newblock {Beyond Chinchilla-Optimal: Accounting for Inference in Language
  Model Scaling Laws}, 2023.
\newblock URL \url{https://arxiv.org/abs/2401.00448}.

\bibitem[Shao et~al.(2024)Shao, Wang, Zhu, Xu, Song, Bi, Zhang, Zhang, Li, Wu,
  and Guo]{shao2024deepseekmath}
Zhihong Shao, Peiyi Wang, Qihao Zhu, Runxin Xu, Junxiao Song, Xiao Bi, Haowei
  Zhang, Mingchuan Zhang, Y.~K. Li, Y.~Wu, and Daya Guo.
\newblock {DeepSeekMath: Pushing the Limits of Mathematical Reasoning in Open
  Language Models}, 2024.
\newblock URL \url{https://arxiv.org/abs/2402.03300}.

\bibitem[Shazeer(2020)]{shazeer2020glu}
Noam Shazeer.
\newblock {GLU Variants Improve Transformer}, 2020.
\newblock URL \url{https://arxiv.org/abs/2002.05202}.

\bibitem[Soldaini et~al.(2024)Soldaini, Kinney, Bhagia, Schwenk, Atkinson,
  Authur, Bogin, Chandu, Dumas, Elazar, Hofmann, Jha, Kumar, Lucy, Lyu,
  Lambert, Magnusson, Morrison, Muennighoff, Naik, Nam, Peters, Ravichander,
  Richardson, Shen, Strubell, Subramani, Tafjord, Walsh, Zettlemoyer, Smith,
  Hajishirzi, Beltagy, Groeneveld, Dodge, and Lo]{soldaini2024dolma}
Luca Soldaini, Rodney Kinney, Akshita Bhagia, Dustin Schwenk, David Atkinson,
  Russell Authur, Ben Bogin, Khyathi Chandu, Jennifer Dumas, Yanai Elazar,
  Valentin Hofmann, Ananya~Harsh Jha, Sachin Kumar, Li~Lucy, Xinxi Lyu, Nathan
  Lambert, Ian Magnusson, Jacob Morrison, Niklas Muennighoff, Aakanksha Naik,
  Crystal Nam, Matthew~E. Peters, Abhilasha Ravichander, Kyle Richardson,
  Zejiang Shen, Emma Strubell, Nishant Subramani, Oyvind Tafjord, Pete Walsh,
  Luke Zettlemoyer, Noah~A. Smith, Hannaneh Hajishirzi, Iz~Beltagy, Dirk
  Groeneveld, Jesse Dodge, and Kyle Lo.
\newblock {Dolma: an Open Corpus of Three Trillion Tokens for Language Model
  Pretraining Research}, 2024.
\newblock URL \url{https://arxiv.org/abs/2402.00159}.

\bibitem[Springer et~al.(2025)Springer, Goyal, Wen, Kumar, Yue, Malladi,
  Neubig, and Raghunathan]{springer2025overtrained}
Jacob~Mitchell Springer, Sachin Goyal, Kaiyue Wen, Tanishq Kumar, Xiang Yue,
  Sadhika Malladi, Graham Neubig, and Aditi Raghunathan.
\newblock {Overtrained Language Models Are Harder to Fine-Tune}, 2025.
\newblock URL \url{https://arxiv.org/abs/2503.19206}.

\bibitem[Su et~al.(2024)Su, Kong, Lin, Jennings, Norick, Kliegl, Patwary,
  Shoeybi, and Catanzaro]{su2024nemotroncc}
Dan Su, Kezhi Kong, Ying Lin, Joseph Jennings, Brandon Norick, Markus Kliegl,
  Mostofa Patwary, Mohammad Shoeybi, and Bryan Catanzaro.
\newblock {Nemotron-CC: Transforming Common Crawl into a Refined Long-Horizon
  Pretraining Dataset}, 2024.
\newblock URL \url{https://arxiv.org/abs/2412.02595}.

\bibitem[Su et~al.(2021)Su, Lu, Pan, Murtadha, Wen, and Liu]{su2021rope}
Jianlin Su, Yu~Lu, Shengfeng Pan, Ahmed Murtadha, Bo~Wen, and Yunfeng Liu.
\newblock {RoFormer: Enhanced Transformer with Rotary Position Embedding},
  2021.
\newblock URL \url{https://arxiv.org/abs/2104.09864}.

\bibitem[{Team OLMo} et~al.(2024){Team OLMo}, Walsh, Soldaini, Groeneveld, Lo,
  Arora, Bhagia, Gu, Huang, Jordan, Lambert, Schwenk, Tafjord, Anderson,
  Atkinson, Brahman, Clark, Dasigi, Dziri, Ettinger, Guerquin, Heineman,
  Ivison, Koh, Liu, Malik, Merrill, Miranda, Morrison, Murray, Nam, Poznanski,
  Pyatkin, Rangapur, Schmitz, Skjonsberg, Wadden, Wilhelm, Wilson, Zettlemoyer,
  Farhadi, Smith, and Hajishirzi]{olmo2024olmo2}
{Team OLMo}, Pete Walsh, Luca Soldaini, Dirk Groeneveld, Kyle Lo, Shane Arora,
  Akshita Bhagia, Yuling Gu, Shengyi Huang, Matt Jordan, Nathan Lambert, Dustin
  Schwenk, Oyvind Tafjord, Taira Anderson, David Atkinson, Faeze Brahman,
  Christopher Clark, Pradeep Dasigi, Nouha Dziri, Allyson Ettinger, Michal
  Guerquin, David Heineman, Hamish Ivison, Pang~Wei Koh, Jiacheng Liu, Saumya
  Malik, William Merrill, Lester James~V. Miranda, Jacob Morrison, Tyler
  Murray, Crystal Nam, Jake Poznanski, Valentina Pyatkin, Aman Rangapur,
  Michael Schmitz, Sam Skjonsberg, David Wadden, Christopher Wilhelm, Michael
  Wilson, Luke Zettlemoyer, Ali Farhadi, Noah~A. Smith, and Hannaneh
  Hajishirzi.
\newblock {2 OLMo 2 Furious}, 2024.
\newblock URL \url{https://arxiv.org/abs/2501.00656}.

\bibitem[Tissue et~al.(2024)Tissue, Wang, and Wang]{tissue2024annealing}
Howe Tissue, Venus Wang, and Lu~Wang.
\newblock {Scaling Law with Learning Rate Annealing}, 2024.
\newblock URL \url{https://arxiv.org/abs/2408.11029}.

\bibitem[Toshniwal et~al.(2024)Toshniwal, Du, Moshkov, Kisacanin, Ayrapetyan,
  and Gitman]{toshniwal2024omi2}
Shubham Toshniwal, Wei Du, Ivan Moshkov, Branislav Kisacanin, Alexan
  Ayrapetyan, and Igor Gitman.
\newblock {OpenMathInstruct-2: Accelerating AI for Math with Massive
  Open-Source Instruction Data}, 2024.
\newblock URL \url{https://arxiv.org/abs/2410.01560}.

\bibitem[Vaswani et~al.(2017)Vaswani, Shazeer, Parmar, Uszkoreit, Jones, Gomez,
  Kaiser, and Polosukhin]{vaswani2017attention}
Ashish Vaswani, Noam Shazeer, Niki Parmar, Jakob Uszkoreit, Llion Jones,
  Aidan~N. Gomez, Lukasz Kaiser, and Illia Polosukhin.
\newblock {Attention Is All You Need}, 2017.
\newblock URL \url{https://arxiv.org/abs/1706.03762}.

\bibitem[Wang et~al.(2025{\natexlab{a}})Wang, Ding, Liu, Wang, Cheng, Guo, Zha,
  and Gong]{wang2025orthogonal}
Ruizhe Wang, Yucheng Ding, Xiao Liu, Yaoxiang Wang, Peng Cheng, Baining Guo,
  Zhengjun Zha, and Yeyun Gong.
\newblock {Beyond Sunk Costs: Boosting LLM Pre-training Efficiency via
  Orthogonal Growth of Mixture-of-Experts}, 2025{\natexlab{a}}.
\newblock URL \url{https://arxiv.org/abs/2510.08008}.

\bibitem[Wang et~al.(2025{\natexlab{b}})Wang, Chen, Xiao, Lv, Yang, Cai, Wang,
  and Li]{wang2025annealing}
Siqi Wang, Zhengyu Chen, Teng Xiao, Zheqi Lv, Jinluan Yang, Xunliang Cai,
  Jingang Wang, and Xiaomeng Li.
\newblock {Scaling and Transferability of Annealing Strategies in Large
  Language Model Training}, 2025{\natexlab{b}}.
\newblock URL \url{https://arxiv.org/abs/2512.13705}.

\bibitem[Wu et~al.(2024)Wu, Gan, Ge, Lu, Wang, Feng, Shan, and
  Luo]{wu2024llamapro}
Chengyue Wu, Yukang Gan, Yixiao Ge, Zeyu Lu, Jiahao Wang, Ye~Feng, Ying Shan,
  and Ping Luo.
\newblock {LLaMA Pro: Progressive LLaMA with Block Expansion}, 2024.
\newblock URL \url{https://arxiv.org/abs/2401.02415}.

\bibitem[Xiong et~al.(2020)Xiong, Yang, He, Zheng, Zheng, Xing, Zhang, Lan,
  Wang, and Liu]{xiong2020prenorm}
Ruibin Xiong, Yunchang Yang, Di~He, Kai Zheng, Shuxin Zheng, Chen Xing,
  Huishuai Zhang, Yanyan Lan, Liwei Wang, and Tie-Yan Liu.
\newblock {On Layer Normalization in the Transformer Architecture}, 2020.
\newblock URL \url{https://arxiv.org/abs/2002.04745}.

\bibitem[Yang et~al.(2025{\natexlab{a}})Yang, Li, Yang, Zhang, Hui, Zheng, Yu,
  Gao, Huang, Lv, Zheng, Liu, Zhou, Huang, Hu, Ge, Wei, Lin, Tang, Yang, Tu,
  Zhang, Yang, Yang, Zhou, Zhou, Lin, Dang, Bao, Yang, Yu, Deng, Li, Xue, Li,
  Zhang, Wang, Zhu, Men, Gao, Liu, Luo, Li, Tang, Yin, Ren, Wang, Zhang, Ren,
  Fan, Su, Zhang, Zhang, Wan, Liu, Wang, Cui, Zhang, Zhou, and
  Qiu]{yang2025qwen3}
An~Yang, Anfeng Li, Baosong Yang, Beichen Zhang, Binyuan Hui, Bo~Zheng, Bowen
  Yu, Chang Gao, Chengen Huang, Chenxu Lv, Chujie Zheng, Dayiheng Liu, Fan
  Zhou, Fei Huang, Feng Hu, Hao Ge, Haoran Wei, Huan Lin, Jialong Tang, Jian
  Yang, Jianhong Tu, Jianwei Zhang, Jianxin Yang, Jiaxi Yang, Jing Zhou,
  Jingren Zhou, Junyang Lin, Kai Dang, Keqin Bao, Kexin Yang, Le~Yu, Lianghao
  Deng, Mei Li, Mingfeng Xue, Mingze Li, Pei Zhang, Peng Wang, Qin Zhu, Rui
  Men, Ruize Gao, Shixuan Liu, Shuang Luo, Tianhao Li, Tianyi Tang, Wenbiao
  Yin, Xingzhang Ren, Xinyu Wang, Xinyu Zhang, Xuancheng Ren, Yang Fan, Yang
  Su, Yichang Zhang, Yinger Zhang, Yu~Wan, Yuqiong Liu, Zekun Wang, Zeyu Cui,
  Zhenru Zhang, Zhipeng Zhou, and Zihan Qiu.
\newblock {Qwen3 Technical Report}, 2025{\natexlab{a}}.
\newblock URL \url{https://arxiv.org/abs/2505.09388}.

\bibitem[Yang et~al.(2025{\natexlab{b}})Yang, Cao, Ma, Yao, Qin, Chen, and
  Zhao]{yang2025lesa}
Yifei Yang, Zouying Cao, Xinbei Ma, Yao Yao, Libo Qin, Zhi Chen, and Hai Zhao.
\newblock {LESA: Learnable LLM Layer Scaling-Up}, 2025{\natexlab{b}}.
\newblock URL \url{https://arxiv.org/abs/2502.13794}.

\bibitem[Yu et~al.(2023)Yu, Jiang, Shi, Yu, Liu, Zhang, Kwok, Li, Weller, and
  Liu]{yu2023metamath}
Longhui Yu, Weisen Jiang, Han Shi, Jincheng Yu, Zhengying Liu, Yu~Zhang,
  James~T. Kwok, Zhenguo Li, Adrian Weller, and Weiyang Liu.
\newblock {MetaMath: Bootstrap Your Own Mathematical Questions for Large
  Language Models}, 2023.
\newblock URL \url{https://arxiv.org/abs/2309.12284}.

\bibitem[Yu et~al.(2025)Yu, Zhang, Zhu, Yuan, Zuo, Yue, Dai, Fan, Liu, Liu,
  Liu, Lin, Lin, Ma, Sheng, Tong, Zhang, Zhang, Zhang, Zhu, Zhu, Chen, Chen,
  Wang, Yu, Song, Wei, Zhou, Liu, Ma, Zhang, Yan, Qiao, Wu, and
  Wang]{yu2025dapo}
Qiying Yu, Zheng Zhang, Ruofei Zhu, Yufeng Yuan, Xiaochen Zuo, Yu~Yue, Weinan
  Dai, Tiantian Fan, Gaohong Liu, Lingjun Liu, Xin Liu, Haibin Lin, Zhiqi Lin,
  Bole Ma, Guangming Sheng, Yuxuan Tong, Chi Zhang, Mofan Zhang, Wang Zhang,
  Hang Zhu, Jinhua Zhu, Jiaze Chen, Jiangjie Chen, Chengyi Wang, Hongli Yu,
  Yuxuan Song, Xiangpeng Wei, Hao Zhou, Jingjing Liu, Wei-Ying Ma, Ya-Qin
  Zhang, Lin Yan, Mu~Qiao, Yonghui Wu, and Mingxuan Wang.
\newblock {DAPO: An Open-Source LLM Reinforcement Learning System at Scale},
  2025.
\newblock URL \url{https://arxiv.org/abs/2503.14476}.

\bibitem[Zellers et~al.(2019)Zellers, Holtzman, Bisk, Farhadi, and
  Choi]{zellers2019hellaswag}
Rowan Zellers, Ari Holtzman, Yonatan Bisk, Ali Farhadi, and Yejin Choi.
\newblock {HellaSwag: Can a Machine Really Finish Your Sentence?}, 2019.
\newblock URL \url{https://arxiv.org/abs/1905.07830}.

\bibitem[Zhang and Sennrich(2019)]{zhang2019rmsnorm}
Biao Zhang and Rico Sennrich.
\newblock {Root Mean Square Layer Normalization}, 2019.
\newblock URL \url{https://arxiv.org/abs/1910.07467}.

\bibitem[Zhang et~al.(2024)Zhang, Zeng, Wang, and Lu]{zhang2024tinyllama}
Peiyuan Zhang, Guangtao Zeng, Tianduo Wang, and Wei Lu.
\newblock {TinyLlama: An Open-Source Small Language Model}, 2024.
\newblock URL \url{https://arxiv.org/abs/2401.02385}.

\bibitem[Zhou et~al.(2023)Zhou, Lu, Mishra, Brahma, Basu, Luan, Zhou, and
  Hou]{zhou2023ifeval}
Jeffrey Zhou, Tianjian Lu, Swaroop Mishra, Siddhartha Brahma, Sujoy Basu,
  Yi~Luan, Denny Zhou, and Le~Hou.
\newblock {Instruction-Following Evaluation for Large Language Models}, 2023.
\newblock URL \url{https://arxiv.org/abs/2311.07911}.

\end{thebibliography}

\end{document}